\documentclass[11pt]{article}
\usepackage[letterpaper,margin=1in]{geometry}
\usepackage[T1]{fontenc}
\usepackage{lmodern}
\usepackage{xspace}
\usepackage[dvipsnames]{xcolor}
\usepackage{graphicx}
\usepackage{amsmath}
\usepackage{amssymb}
\usepackage[numbers,sort&compress]{natbib}
\usepackage[hyphens]{url}
\usepackage[format=plain,labelformat=simple,labelsep=period,font=small]{caption}
\usepackage{float}

\newif\ifNB  \NBtrue   %
\newif\ifJZ  \JZtrue   %
\newif\ifKT  \KTtrue   %

\definecolor{wacvblue}{rgb}{0.21,0.49,0.74}
\usepackage[pagebackref,breaklinks,colorlinks,allcolors=wacvblue]{hyperref}

\usepackage{amsmath, amssymb, amsthm}
\usepackage{booktabs}
\usepackage{array}
\usepackage{enumitem}
\setlist{nosep}
\usepackage{algorithm}
\usepackage{algpseudocode}
\usepackage[capitalize]{cleveref}

\usepackage{tikz}
\usetikzlibrary{arrows.meta,backgrounds}
\definecolor{auditblue}{RGB}{55,90,135}
\definecolor{leakred}{RGB}{150,60,55}
\definecolor{premisegray}{RGB}{95,95,95}
\definecolor{gapgray}{RGB}{226,226,226}

\usepackage{pifont}
\definecolor{tickgreen}{RGB}{45,105,70}
\definecolor{crossgrey}{RGB}{150,150,150}
\definecolor{nadash}{RGB}{160,160,160}
\definecolor{trustcol}{RGB}{233,238,243}
\definecolor{strataband}{RGB}{240,243,246}
\definecolor{rule}{RGB}{110,110,110}
\newcommand{\gapok}{\textcolor{tickgreen}{\ding{51}}}
\newcommand{\gapno}{\textcolor{crossgrey}{\ding{55}}}
\newcommand{\gapna}{\textcolor{nadash}{\textemdash}}

\theoremstyle{plain}
\newtheorem{theorem}{Theorem}
\newtheorem{lemma}{Lemma}

\newtheorem{corollary}{Corollary}
\theoremstyle{definition}
\newtheorem{definition}{Definition}
\theoremstyle{remark}

\crefname{theorem}{Theorem}{Theorems}
\crefname{lemma}{Lemma}{Lemmas}
\crefname{proposition}{Proposition}{Propositions}
\crefname{definition}{Definition}{Definitions}
\crefname{corollary}{Corollary}{Corollaries}
\crefname{algorithm}{Algorithm}{Algorithms}

\title{STRATA: Certified Per-Subpopulation Privacy Bounds for Long-Tail Vision under Differential Privacy}

\author{Sabari Shanmugam \and Nick Barnes \and Jing Zhang \and Kerry Taylor}
\date{\normalsize
  School of Computing, The Australian National University, Canberra, Australia\\
  \texttt{\{sabari.shanmugam, nick.barnes, jing.zhang, kerry.taylor\}@anu.edu.au}}

\begin{document}
\maketitle
\begingroup
\renewcommand\thefootnote{}%
\footnotetext{Accepted at the IEEE/CVF Winter Conference on Applications of Computer Vision (WACV) 2027.\\
{\scriptsize\copyright\ 2027 IEEE. Personal use of this material is permitted. Permission from IEEE must be obtained for all other uses, in any current or future media, including reprinting/republishing this material for advertising or promotional purposes, creating new collective works, for resale or redistribution to servers or lists, or reuse of any copyrighted component of this work in other works.}}%
\endgroup

\begin{abstract}
Vision models trained on sensitive, long-tailed data are protected by differential privacy, which reports a single privacy level for the whole dataset. Whether that protection reaches the rare classes as tightly as the common ones is not checked, although those classes are often the ones that matter most. We introduce STRATA, a stratified one-run audit that certifies a privacy lower bound for each subpopulation, and a detection-power theory that states when that certificate is informative. The fewer examples a group has, the less power the audit has, so a weak result on the rare tail can reflect the audit's limited power rather than the tail's safety. The certificate is a per-decile privacy bound, valid across all deciles at once under arbitrary dependence. STRATA pairs it with a cheap, reference-free proxy that shows the direction of leakage. The tail memorises more than the head, a $2.4\times$ gap on CIFAR-100-LT that holds across four DP optimizers and exceeds the certified privacy disparity. The certified bound shows how much, wherever the audit has the power to measure it. On the small tail it starts low and rises toward the proxy's ordering as more shadow models are added, on CIFAR-100-LT and Tiny-ImageNet-LT, with ImageNet-100-LT as a larger-scale feasibility check. STRATA thereby finds, at a given shadow budget, the privacy level below which the audit can no longer certify the rarest classes, the ones that most need protection.
\end{abstract}

\section{Introduction}
\label{sec:intro}

Computer vision models are increasingly trained on images people would not want exposed, from medical scans to faces to footage from monitoring cameras. This data is long-tailed~\cite{liu2019openworld}, and the rare classes are often the ones that matter most, a rare finding in a diagnostic set or a rare event in a camera feed against a large common background. Differential privacy is the standard protection, reporting a single privacy budget $\varepsilon$ for the whole dataset~\cite{abadi2016deep}, which DP-SGD obtains by clipping each per-sample gradient and adding calibrated Gaussian noise. Privacy can leak through what a model memorises, the signal a membership-inference attack exploits. Rare classes can be learned only by memorising their few examples~\cite{feldman2020memorization}, and differential privacy destroys that memorisation at a documented accuracy cost~\cite{bagdasaryan2019}, while the privacy cost is far less settled. The leakage concentrates on the tail, often the subpopulation a practitioner most needs to protect, while the single $\varepsilon$ covers the whole dataset. That budget is silent on which subpopulation spends it, and nothing certifies the bound for a named group.

Three lines of work each capture part of the picture. Memorisation analysis locates leakage on the rare classes but states no privacy bound~\cite{feldman2020memorization}. Disparate-vulnerability and membership-inference studies resolve it to a subpopulation, but report attack rates~\cite{hu2025longtail,kulynych2022disparate} or asymptotic theory~\cite{zhang2026longtail,xu2026twolayer} rather than a certified bound. Privacy auditing certifies a lower bound on $\varepsilon$~\cite{steinke2023oneshot,pillutla2023lidp,mahloujifar2025fdp}, but for the dataset as a whole, and per-instance accounting~\cite{yu2022individual,feldman2021individual} resolves single points rather than a named group. The cell that is certified and per-subpopulation at once, valid jointly across groups, is empty~(\cref{fig:gap}).

STRATA fills that cell, certifying a privacy lower bound for each class-frequency decile, the classes grouped by how often they appear from the common head to the rare tail, jointly valid across deciles, and saying when that certificate can be trusted. The bound is an estimate from below. Beneath the dataset ceiling, each decile has a fixed true leakage $\varepsilon_{\mathrm{true},k}$. The audit certifies a lower bound on it that climbs toward the truth as the shadow count grows, never above it. A rising bound on the tail is the estimate gaining power on a fixed quantity. The smaller the group, the weaker the audit's power, so the rare tail is the first it cannot certify~(\cref{fig:regime-map}). On monitoring-camera imagery, the sensitive content is itself the rare class, exactly where the audit is least able to certify.

\begin{figure}[t]
\centering
{\footnotesize
\setlength{\tabcolsep}{4.5pt}
\renewcommand{\arraystretch}{1.1}
\begin{tabular}{@{}lcccc@{}}
\toprule
 & \shortstack{Per named\\group} & \shortstack{Certified\\$\varepsilon$} & \shortstack{Valid\\jointly} & \shortstack{\bfseries Flags its\\\bfseries blind spot} \\
\midrule
\shortstack[l]{Memorisation \textit{(premise)}\\{\scriptsize\cite{feldman2020memorization,feldman2020longtail}}} & \gapok & \gapna & \gapna & \gapna \\
\shortstack[l]{MIA / two-layer\\{\scriptsize\cite{chang2021privacyrisks,hu2025longtail,kulynych2022disparate,xu2026twolayer,yang2025fairness,zhang2026longtail}}} & \gapok & \gapno & \gapno & \gapno \\
\shortstack[l]{Audit / per-instance\\{\scriptsize\cite{feldman2021individual,mahloujifar2025fdp,nasr2023tight,pillutla2023lidp,steinke2023oneshot,yu2022individual}}} & \gapno & \gapok & \gapno & \gapno \\
\midrule
\textbf{STRATA} & \gapok & \gapok & \gapok & \gapok \\
\bottomrule
\end{tabular}}
\caption{\textbf{The capability gap.} Each prior thread supplies part of what a per-subpopulation privacy certificate needs and STRATA supplies all of it. Long-tail memorisation locates leakage on the tail but makes no privacy claim. Membership-inference, disparate-vulnerability, and two-layer theory name the group but certify no bound. One-run auditing and per-instance accounting certify $\varepsilon$ but not for a named group. Only STRATA does all four and flags when its own certificate is blind.}
\label{fig:gap}
\end{figure}

We extend the Steinke-Nasr-Jagielski one-run audit~\cite{steinke2023oneshot} to a stratified setting. The audit includes each example in training by an independent coin flip and guesses those flips from the released model. We evaluate it over $N$ shadow models, independent reruns each on a fresh random half of the data, so the guesses accumulate. Here $N$ raises only the statistical power of the audit, at a cost that \cref{cor:saturation} prices, and leaves the audited guarantee unchanged.

\begin{figure*}[t]
\centering
\includegraphics[width=\linewidth]{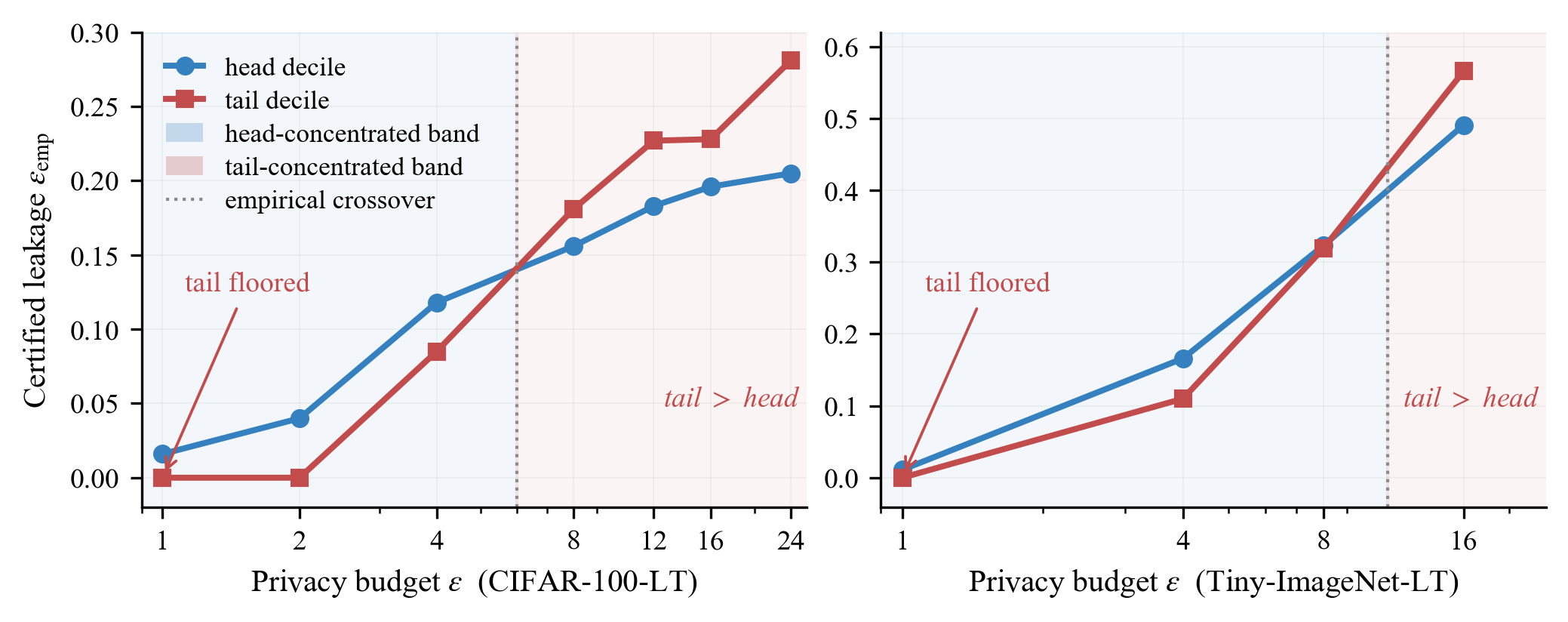}
\caption{Certified leakage on the head and tail deciles as the privacy budget $\varepsilon$ relaxes, at imbalance $\rho=100$ under DP-SGD, on CIFAR-100-LT with WRN-16-4-GN (left) and Tiny-ImageNet-LT with ResNet-18-GN (right). The blue band is the head-concentrated regime and the red band the tail-concentrated one, split at the empirical crossover. On both datasets the head certifies leakage throughout while the tail is floored at strict privacy, where the audit has too little power to certify it, then lifts off and overtakes the head as $\varepsilon$ grows. The full sweep is in \cref{fig:regime-map}. Every point uses $N=16$ shadow models except $\varepsilon\in\{1,4,8,12\}$ on CIFAR-100-LT and $\varepsilon\in\{4,8\}$ on Tiny-ImageNet-LT, which use $N=64$ (appendix, Tab.~S1 and~S5).}
\label{fig:teaser}
\end{figure*}

We make three contributions.

\noindent\textbf{C1 (Method).} STRATA measures privacy one subpopulation at a time. One audit certifies a privacy lower bound for each class-frequency group, in place of the usual single bound for the whole dataset. The per-group bounds hold at once, so any one can be read on its own even though every group shares the same shadow runs. A below-dataset bound is not itself new, since per-instance accounting~\cite{yu2022individual,feldman2021individual} already gives one. What is new is a certified bound for a named, data-defined group, valid alongside the others and paired with a theory of when to trust it (C2). \Cref{sec:discussion} separates it from the aggregate audit that hides which group leaks.

\noindent\textbf{C2 (Theory).} We introduce a detection-power theory for stratified auditing and prove a per-group detection floor $\tau_0(k) = z_{1-\alpha_k}/(2\sqrt{n_k N})$ (\cref{thm:audit-floor}), which falls as $1/\sqrt{n_k N}$ in the group size $n_k$ and the shadow count $N$. Below it the audit drops under even odds of detecting leakage. To our knowledge this is the first detection floor stated per subpopulation. At a given shadow budget, the floor identifies the privacy level below which this audit cannot verify tail protection. It also explains why the certified bound bottoms out on the tail and rises as more shadows are trained.

\noindent\textbf{C3 (Empirical).} We map per-subpopulation privacy on CIFAR-100-LT across four DP optimizers and replicate the pattern on Tiny-ImageNet-LT and ImageNet-100-LT under DP-SGD (\cref{fig:regime-map}). On a reference-free proxy the rare tail memorised more than the head throughout, a direction the audit's raw per-guess bias confirms for all four optimizers. The bias is a property of the leakage, stable in the shadow budget within its sampling error. The certified bound, discounted where the tail sample is small, climbs toward the same ordering as the shadow budget grows~(\cref{fig:teaser}). The proxy is stable across the four optimizers to $9.3\%$ on the WRN backbone.

\section{Related Work}
\label{sec:related}

\noindent\textbf{Differential privacy in vision.} DP-SGD is the standard way to train image models on sensitive data~\cite{abadi2016deep,de2022dpscale}. It clips each per-sample gradient and adds Gaussian noise, and an accountant composes the per-step cost into one $(\varepsilon,\delta)$ for the run~\cite{gopi2021numerical}. The budget is reported for the dataset as a whole.

\noindent\textbf{The long tail pays more.} Rare classes are learned by memorising their few examples~\cite{feldman2020memorization,feldman2020longtail,garg2023curvature,ravikumar2024unveiling}, which is what DP is built to prevent. Under DP they lose the most accuracy~\cite{bagdasaryan2019}, the known accuracy cost of the long tail, while the privacy cost per group is far less settled, with disparate vulnerability and group privacy risk reported even on balanced data~\cite{kulynych2022disparate,yang2025fairness}. Attack-rate studies report higher membership-inference success on rare classes~\cite{hu2025longtail,truex2019effects,chang2021privacyrisks}, and recent analyses argue the tail leaks more~\cite{zhang2026longtail,xu2026twolayer}, but report attack rates or asymptotics, not a privacy bound.

\noindent\textbf{Privacy auditing.} Auditing turns an attack into a statistical lower bound on $\varepsilon$~\cite{nasr2023tight}. The one-run audit of Steinke, Nasr and Jagielski~\cite{steinke2023oneshot} reaches this from a single training run, by treating each example as an independent inclusion coin and inverting the count of correct membership guesses, and later work tightens the inversion~\cite{annamalai2024nearly,mahloujifar2025fdp} or randomises the canaries~\cite{pillutla2023lidp}. Stronger membership scorers raise audit power~\cite{shokri2017membership,carlini2022membership,zarifzadeh2024rmia}, and careful canary design matters~\cite{maddock2023canife,aerni2024misleading}. All of it reports one $\varepsilon$ for the dataset.

\noindent\textbf{Per-instance privacy.} Individual and per-instance accounting~\cite{yu2022individual,feldman2021individual} tighten the budget for single points under the trained mechanism. They do not certify a named subpopulation, and they are not run as a stratified audit with joint validity across groups. STRATA fills this gap, certifying a per-subpopulation $\varepsilon$ lower bound valid jointly across groups from the same runs, and saying when that certificate is informative. \Cref{fig:gap} draws this comparison row by row against the works cited above. It is also the only one measured across DP-SGD and three adaptive DP optimizers. The closest concurrent adaptive-DP analysis~\cite{compagnoni2026adaptive} studies optimizer dynamics under privacy without a per-group audit.

\section{Preliminaries}
\label{sec:prelim}

\noindent\textbf{Differential privacy.} A randomised mechanism $M$ is $(\varepsilon,\delta)$-differentially private~\cite{dworkroth2014algorithmic} if for all datasets $D,D'$ that differ in one example and all events $E$,
\begin{equation}
\Pr[M(D)\in E] \le e^{\varepsilon}\,\Pr[M(D')\in E] + \delta .
\end{equation}
A smaller $\varepsilon$ means a smaller change in the output distribution when one example is added or removed, so stronger privacy. DP-SGD reports the $\varepsilon$ it spends over the run.

\noindent\textbf{One-run auditing.} An audit measures the privacy a run actually spends. The one-run audit~\cite{steinke2023oneshot} sets each example's inclusion bit by an independent fair coin, in or out, trains on the included examples, and has an adversary, given the trained model, produce a guess for each bit. We run it over $N$ shadow models, independent reruns each on a fresh random half of the data, and pool the guesses. Under $(\varepsilon,\delta)$-DP, over $m$ guesses the count of correct ones exceeds any threshold with no higher probability than a $\mathrm{Binomial}(m, e^{\varepsilon}/(e^{\varepsilon}+1))$ draw, up to an $O(m\delta)$ correction~\cite{steinke2023oneshot}. The smallest $\varepsilon$ under which a count at least as large as the one observed has probability at least $\alpha$ is therefore a lower bound $\varepsilon_{\mathrm{emp}} \le \varepsilon_{\mathrm{true}}$ that fails with probability at most $\alpha$. We write \textsc{SnjInvert} for this map from the count to $\varepsilon_{\mathrm{emp}}$.

\noindent\textbf{Membership scorer.} The adversary scores each example by how strongly the model fits it, through the loss rank $r(x;\theta)$ of $x$ across its shadow models. A high rank is guessed in. We use one scorer for every stratum and cross-check the ranking with RMIA~\cite{zarifzadeh2024rmia}.

\section{The STRATA Audit}
\label{sec:method}

STRATA runs the one-run audit and reads it out one subpopulation at a time. We define the per-subpopulation target (\cref{sec:method-def}), give the stratified audit and its joint validity (\cref{sec:method-audit}), show when the audit has the power to certify (\cref{sec:method-floor}), and measure leakage where it does not (\cref{sec:method-proxy}).

\subsection{Per-subpopulation privacy}
\label{sec:method-def}

A single $\varepsilon$ asks whether changing any one example changes the model. We ask it per group. Partition the training set into $K$ strata $S_1,\dots,S_K$ by class frequency, from the head decile $S_1$ to the tail decile $S_K$. We use stratum, group, decile, and subpopulation interchangeably.

\begin{definition}[Per-subpopulation privacy]
\label{def:per-stratum-eps}
Two datasets are $k$-adjacent if they differ in one example drawn from stratum $S_k$. The mechanism is $(\varepsilon,\delta)$-DP at stratum $k$ if the DP inequality holds for every $k$-adjacent pair. The per-stratum privacy parameter $\varepsilon_{\mathrm{true},k}$ is the smallest such $\varepsilon$.
\end{definition}

Since $k$-adjacency is a special case of adjacency, $\varepsilon_{\mathrm{true},k} \le \varepsilon_{\mathrm{true}}$ for every $k$. The dataset budget is an upper bound on what any one subpopulation spends, and the per-stratum values can differ widely beneath it. STRATA estimates each $\varepsilon_{\mathrm{true},k}$ from below, so the accountant's $\varepsilon$ and the audit together bracket it.

\subsection{A stratified one-run audit}
\label{sec:method-audit}

\Cref{alg:strata} trains $N$ shadow models, each on a fresh random half of the data, scores every example, and guesses its inclusion bit. The guesses are pooled within each stratum and inverted once per stratum.

\begin{algorithm}[t]
\caption{STRATA stratified one-run audit}
\label{alg:strata}
\begin{algorithmic}[1]
\Require training set $D$, class-frequency deciles $\{S_k\}_{k=1}^{K}$, shadow count $N$, level $\alpha$, target $\delta$
\Ensure certified per-decile lower bounds $\varepsilon_{\mathrm{emp},1},\dots,\varepsilon_{\mathrm{emp},K}$
\For{$j = 1, \ldots, N$}
    \State sample fresh inclusion bits $B_{ij} \sim \mathrm{Bernoulli}(\tfrac{1}{2})$ for every $x_i \in D$
    \State train shadow model $\theta_j$ on $\{x_i : B_{ij} = 1\}$
    \State guess $\widehat{B}_{ij}$ for every $x_i$ from its loss rank $r(x_i; \theta_j)$
\EndFor
\For{$k = 1, \ldots, K$}
    \State $G_k \gets \sum_{i \in S_k}\sum_{j=1}^{N} \mathbf{1}[\widehat{B}_{ij} = B_{ij}]$ \Comment{correct guesses, $m_k = n_k N$ trials}
    \State $\varepsilon_{\mathrm{emp},k} \gets \textsc{SnjInvert}(G_k, m_k, \alpha/K, \delta)$ \Comment{Bonferroni, $\alpha_k = \alpha/K$}
\EndFor
\State \Return $\{\varepsilon_{\mathrm{emp},k}\}_{k=1}^{K}$, jointly valid at family-wise level $\alpha$
\end{algorithmic}
\end{algorithm}

Stratum $k$ holds $n_k = |S_k|$ examples, so it contributes $m_k = n_k N$ guesses across the $N$ shadows. Let $G_k$ count the correct guesses. When the mechanism leaks nothing about stratum $k$, the released models are independent of its inclusion pattern, and each guess is a fair coin.

\begin{lemma}[Clean null]
\label{lem:clean-null}
If $\varepsilon_{\mathrm{true},k} = 0$ and $\delta = 0$, then $G_k \sim \mathrm{Binomial}(m_k,\tfrac{1}{2})$.
\end{lemma}

Inverting $G_k$ against this null gives the one-sided lower bound $\varepsilon_{\mathrm{emp},k}$. For $\delta>0$ the null shifts by $O(m_k\delta)$, about $0.6$ guesses at our $\delta=10^{-5}$ and negligible against the threshold, as detailed in the appendix (Sec.~B.3). Auditing $K$ strata at once raises the chance that some bound is violated by noise alone, so we split the level with Bonferroni at $\alpha_k = \alpha/K$.

\begin{theorem}[Family-wise validity]
\label{thm:strata-audit}
With $\alpha_k = \alpha/K$, the family $\{\varepsilon_{\mathrm{emp},k}\}_{k=1}^{K}$ satisfies $\varepsilon_{\mathrm{emp},k} \le \varepsilon_{\mathrm{true},k}$ for all $k$ at once with probability at least $1-\alpha$, under any dependence across strata.
\end{theorem}

\emph{Proof sketch.} Each stratum's SNJ inversion is a valid one-sided lower bound at level $\alpha_k = \alpha/K$, so a union bound over the $K$ strata caps the chance that any bound is violated at $K \cdot \alpha/K = \alpha$, with no independence assumption. Bonferroni therefore makes the guarantee distribution-free across groups. Each per-cell direction test asks whether a stratum's tail certifies above its head, and Holm step-down~\cite{holm1979simple} rejects more of these tests at the same family-wise guarantee. That extra power covers only the rejections, not the certified bounds. A step-down's data-dependent thresholds do not invert to simultaneous confidence bounds, which only the fixed Bonferroni level provides. The full argument, including the justification for pooling the $N$ shadows, is in the appendix (Sec.~B.2).

\subsection{When the audit can certify}
\label{sec:method-floor}

A certified bound of zero does not mean no leakage. It can mean the audit lacked power to see it. The effect at which the stratum-$k$ audit reaches even odds of certifying is set by its sample size. Let $p_k = \Pr[\widehat{B}_{ij} = B_{ij}]$ be the per-guess accuracy in stratum $k$, equal to $\tfrac{1}{2}$ under the clean null.

\begin{theorem}[Detection floor]
\label{thm:audit-floor}
At level $\alpha_k$, the per-guess bias at which the stratum-$k$ audit's alternative mean $\mathbb{E}[G_k]$ reaches the critical value of the $\mathrm{Binomial}(m_k,\tfrac{1}{2})$ null is
\begin{equation}
\tau_0(k) \;=\; \frac{z_{1-\alpha_k}}{2\sqrt{n_k N}},
\end{equation}
the power-$\tfrac{1}{2}$ contour for near-symmetric alternatives, a reference level rather than a hard cutoff. Below it the audit is under-powered and the certificate increasingly discounted.
\end{theorem}

\emph{Proof sketch.} Equating the level-$\alpha_k$ critical value of the $\mathrm{Binomial}(m_k,\tfrac12)$ null with the alternative mean $m_k p_k$ gives the bias $\tau_0(k)$ at which power reaches $\tfrac12$. Only the alternative mean enters, so the threshold needs no model of the alternative. The normal step is exact up to a gap negligible against $\sqrt{m_k}$, confirmed at the tail in \cref{fig:floor-empirical}. The full argument is in the appendix (Sec.~B.3).

The floor falls as $1/\sqrt{n_k N}$, low for the large head and high for the small tail, so with the same leakage in every class the head certifies while the tail is discounted toward zero.

As $\varepsilon$ relaxes, the true effect grows, the tail clears its floor, and its certified bound rises past the head, the crossover read in \cref{sec:exp-cert}.

\begin{corollary}[Shadow cost of the tail]
\label{cor:saturation}
To reach power $\tfrac{1}{2}$ at a per-guess bias of size $s$ in stratum $k$, the audit needs $N \ge z_{1-\alpha_k}^2 / (4\,n_k\,s^2)$ shadow models. The count grows as $1/n_k$, so the tail's shadow cost relative to the head's is the head-to-tail decile size ratio, about $70\times$ at $\rho=100$, smaller than $\rho$ here because deciles pool ten classes each.
\end{corollary}

This is the certifiability frontier, the shadow budget at which the tail becomes auditable, and it grows with the imbalance. The floor is a property of this audit, the one-run inversion of a loss-rank scorer, not of subgroup certification itself. A stronger scorer~\cite{zarifzadeh2024rmia} raises the measured bias at the same leakage and a tighter inversion~\cite{annamalai2024nearly,mahloujifar2025fdp} certifies more from the same count, so either moves the frontier toward stricter privacy budgets without changing the $1/\sqrt{n_k N}$ law.

\subsection{Measuring leakage below the floor}
\label{sec:method-proxy}

Below the floor the count-based audit is silent, but the leakage is still there to measure. We read it with a reference-free proxy. The soft-memorisation gap of stratum $k$ is the gap in mean clipped cross-entropy loss\footnote{We score with the clipped loss rather than the confidence $p_\theta(y \mid x)$, which saturates toward zero on the hard tail examples and collapses the tail gap that the loss scale preserves.} between its held-out and held-in examples,
\begin{equation}
\begin{aligned}
\mathrm{mem}^{\mathrm{soft}}_k &= \mathbb{E}_{\mathrm{out}}\!\left[\ell^B(x)\right] - \mathbb{E}_{\mathrm{in}}\!\left[\ell^B(x)\right], \\
\ell^B(x) &= \min\!\big(-\ln p_\theta(y \mid x),\, B\big),
\end{aligned}
\end{equation}
with $B = -\ln(10^{-6}) \approx 13.82$. Each expectation is over the mechanism's randomness with $x$ held in or out, averaged across the stratum. In words, $\mathrm{mem}^{\mathrm{soft}}_k$ is how much lower the model's loss is, in nats, on the stratum's training examples than on its held-out examples, capped at $B$ per example. Zero means held-in and held-out examples have the same mean clipped loss. The clamp bounds the scorer's output range for \cref{thm:soft-hard}. It rarely binds on the main-table cells, where the loss seldom reaches it.

\begin{theorem}[Proxy lower bound]
\label{thm:soft-hard}
The soft-memorisation gap, scaled by its output bound $B$, lower-bounds the total-variation distance between the held-in and held-out loss distributions of stratum $k$, which differential privacy upper-bounds by $\tanh(\varepsilon_{\mathrm{true},k}/2)$ at $\delta=0$~\cite{kairouz2015composition}. Hence $\varepsilon_{\mathrm{true},k} \ge 2\,\mathrm{artanh}(\mathrm{mem}^{\mathrm{soft}}_k / B)$, so any positive gap certifies positive leakage, with an $O(\delta)$ correction under approximate DP.
\end{theorem}

\emph{Proof sketch.} The score is a function of the released model, so a gap measured in it lower-bounds the gap between the held-in and held-out model distributions, which differential privacy caps. Three standard steps make this precise. Total variation is at least half the mean gap of any test function bounded by one~\cite{levin2017markov}, so the clipped loss rescaled to $[-1,1]$ lower-bounds the score's total-variation distance by the measured gap over $B$. The data-processing inequality carries this up to the model distributions. Differential privacy caps that distance at $\tanh(\varepsilon_{\mathrm{true},k}/2)$~\cite{kairouz2015composition}. Chaining and inverting gives $\varepsilon_{\mathrm{true},k} \ge 2\,\mathrm{artanh}(\mathrm{mem}^{\mathrm{soft}}_k/B)$ at $\delta=0$, with the $O(\delta)$ approximate-DP correction deferred to the full proof in the appendix (Sec.~B.5).

\Cref{thm:soft-hard} certifies the sign of the leakage, not its magnitude. Any positive gap certifies $\varepsilon_{\mathrm{true},k} > 0$, but it does not pin the magnitude. Pinning the magnitude is the certified audit's role, so the two instruments are complementary.

Certifying that sign from finite samples needs a bootstrap lower bound on the gap, and at the small tail that bound spans zero at strict privacy, just as the count audit floors there. Both floors scale with the stratum size $n_k$, the proxy through its bootstrap width and the audit through the binomial threshold. The two instruments share the $1/\sqrt{n_k}$ scaling, while the constant depends on the scorer and the inversion (\cref{sec:method-floor}). Below its floor the proxy reads only as a point estimate, which agrees in direction with the certified bound once the audit has the power to certify.

\section{Experiments}
\label{sec:exp}

We ask whether the per-subpopulation budget protects the tail as tightly as the head, and whether the certified bound and the leakage proxy agree in direction once the audit has the power to certify. No other audit certifies per stratum, so the comparisons are against the unstratified one-run audit on the same shadows (\cref{sec:discussion}) and against the direction of a membership attack (\cref{tab:headtohead}).

\subsection{Setup}
\label{sec:exp-setup}

\begin{table}[t]
\centering
\footnotesize
\setlength{\tabcolsep}{4pt}
\begin{tabular}{@{}ll@{}}
\toprule
Component & Choice \\
\midrule
Datasets & CIFAR-100-LT, Tiny-ImageNet-LT, ImageNet-100-LT \\
Backbones & WRN-16-4-GN, ResNet-18-GN, ResNet-50-GN \\
Optimizers & DP-SGD, DP-Adam, DP-AdamW, DP-Muon \\
Imbalance $\rho$ & $\{1, 10, 20, 30, 50, 100, 200\}$ \\
Budget $\varepsilon$ & $\{1, 2, 4, 8, 12, 16, 24, 32, 48\}$ \\
Audit & $N{=}16$ (up to $64$), $\alpha{=}0.05$, $\delta{=}10^{-5}$, $K{=}10$ \\
\bottomrule
\end{tabular}
\caption{Experimental configuration.}
\label{tab:setup}
\end{table}

We audit the datasets, optimizers, and privacy-imbalance grid of \cref{tab:setup}, citing Tiny-ImageNet-LT~\cite{le2015tiny}, DP-AdamW~\cite{sun2025dpadamw}, and DP-Muon~\cite{jordan2024muon,shanmugam2026dpmuon}. Each dataset is stratified into $K=10$ class-frequency deciles, head to tail. Each configuration trains $N$ shadow models on fresh random halves, scores every example by its loss rank, and cross-checks with RMIA~\cite{zarifzadeh2024rmia}. The audit therefore costs $N$ half-data training runs per configuration, $16$ by default and $64$ at most, with no change to the training recipe being audited, and \cref{cor:saturation} sets how that budget scales with the stratum. We invert each decile at family-wise level $\alpha=0.05$ with Bonferroni and report Holm step-down alongside. Where the certificate is floored we read the leakage with the reference-free soft-memorisation gap $\mathrm{mem}^{\mathrm{soft}}$ of \cref{thm:soft-hard}, reported as the tail-over-head ratio.

\subsection{Per-subpopulation certification}
\label{sec:exp-cert}

\begin{figure*}[t]
\centering
\includegraphics[width=\linewidth]{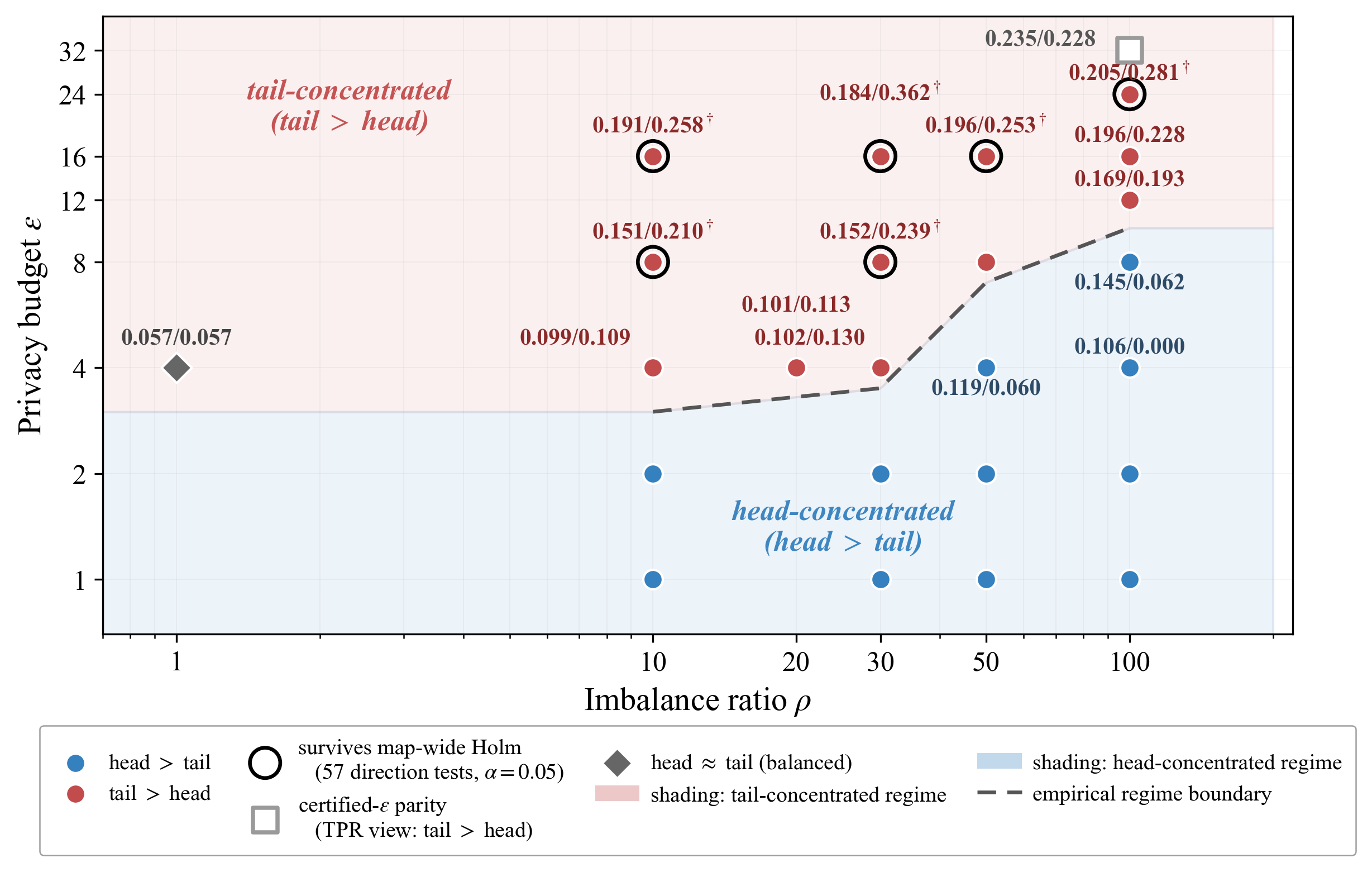}
\caption{Certified per-subpopulation $\varepsilon$ across the privacy-budget and imbalance plane on CIFAR-100-LT under DP-SGD. Each of the $25$ points is one pooled inversion of the stratified audit at the same shadow budget $N=16$, annotated with its head/tail certified $\varepsilon$, so the shadow count does not vary across the map. The red shading marks the tail-concentrated regime, where the tail certifies above the head, the blue shading the head-concentrated regime, and the dashed line is the empirical boundary between them. Cells with a solid ring and $\dagger$ survive Holm step-down at $\alpha=0.05$ across the map-wide family of $57$ direction tests, distinct from the $K{=}10$ deciles within each cell. The open grey square at $(\rho=100, \varepsilon=32)$ reads near parity at $N=16$ but rises to $1.37$ in a separate $N=64$ run, a limit of audit power rather than a true parity (\cref{thm:audit-floor}). The grey diamond at $(\rho=1, \varepsilon=4)$ is the balanced-data anchor.}
\label{fig:regime-map}
\end{figure*}

\Cref{fig:regime-map} maps certified leakage direction across the privacy-budget and imbalance plane on CIFAR-100-LT (appendix, Tab.~S1 and~S2). The tail certifies higher leakage than the head over most of the plane, and the boundary moves to looser budgets as imbalance grows, so the more imbalanced the data, the larger the budget at which the tail first certifies above the head. Across the map-wide Holm family of $57$ test cells, spanning all four optimizers on CIFAR-100-LT and DP-SGD on Tiny-ImageNet-LT, ten survive Holm step-down at family-wise level $\alpha=0.05$, all of them tail-over-head, six on the CIFAR-100-LT DP-SGD plane shown here. At strict privacy the reading flips to head-concentrated, a band that \cref{thm:audit-floor} attributes to the audit losing power on the small tail.

Along the imbalance axis at $\varepsilon=4$ (appendix, Tab.~S2) the two instruments part. The proxy ratio rises from $1.10$ on balanced data to $4.6$ at $\rho=200$, while the certified tail-over-head ratio rises to $1.27$ at $\rho=30$, falls to $0.51$ at $\rho=50$, and floors at zero at $\rho=100$ (\cref{fig:regime-map}) and $200$, the $\rho=100$ tail lifting to $0.72$ at $N=64$. Imbalance raises the tail's leakage and shrinks the tail decile at once, so the floor rises as $1/\sqrt{n_k}$ (\cref{thm:audit-floor}) while the leakage beneath it grows, which is the mechanism behind the boundary's climb.

\Cref{fig:teaser} reads the $\rho=100$ column of this map, with $\varepsilon\in\{1,4,8,12\}$ rerun at $N=64$. As the budget relaxes the head certifies leakage throughout while the tail is floored at strict privacy, then lifts off and overtakes the head. It reproduces on CIFAR-100-LT and Tiny-ImageNet-LT under different backbones (appendix, Tab.~S5).

\subsection{Detection versus estimation}
\label{sec:exp-detest}

\begin{figure}[t]
\centering
\includegraphics[width=0.62\linewidth]{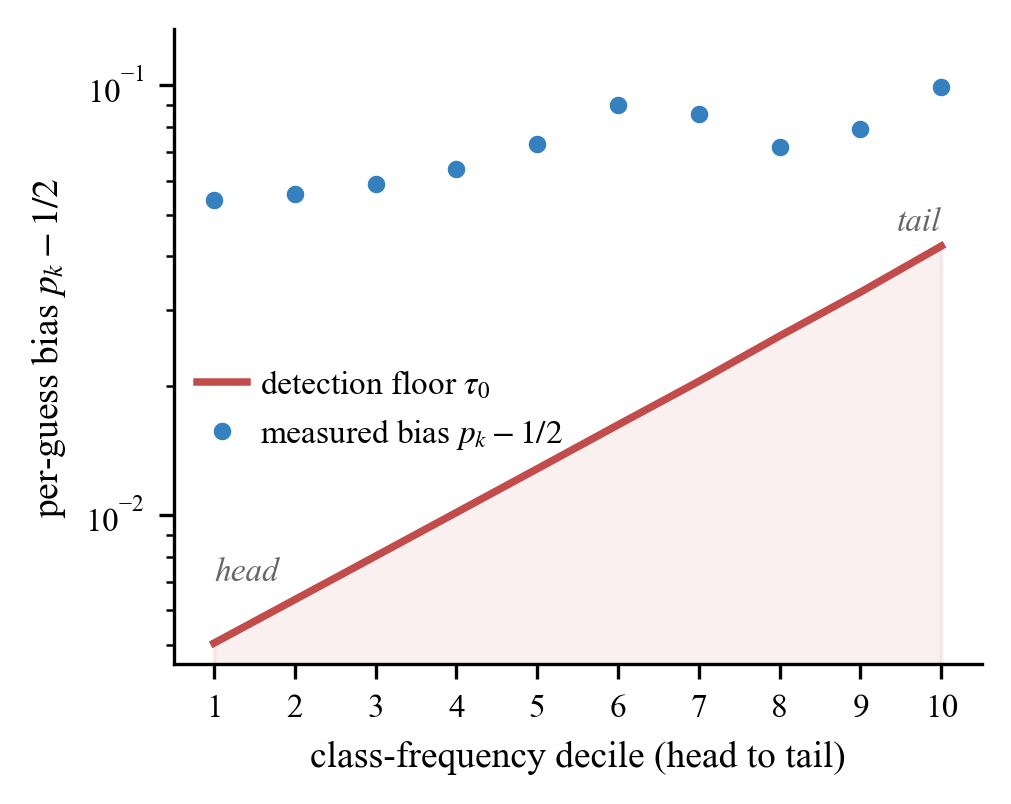}
\caption{Empirical validation of the detection floor of \cref{thm:audit-floor}. For CIFAR-100-LT under DP-SGD at $\rho{=}100$, $\varepsilon{=}16$, $N{=}16$, each blue point is the measured per-guess bias of one decile and the red curve is its floor $\tau_0(k) = z_{1-\alpha_k}/(2\sqrt{n_k N})$, set by the decile size $n_k$. The bias rises toward the tail, but its floor rises faster because $n_k$ shrinks. Every decile clears its floor here, the tail by the thinnest margin.}
\label{fig:floor-empirical}
\end{figure}

\Cref{fig:floor-empirical} validates \cref{thm:audit-floor} empirically. The measured per-guess bias rises toward the tail, so the tail reads higher on the audit's own statistic, but the detection floor rises faster because the tail deciles are small. At $\varepsilon=16$ on this CIFAR-100-LT DP-SGD cell every decile clears its floor, the tail by the thinnest margin, so it is the first to floor as the budget tightens.

\begin{figure}[t]
\centering
\includegraphics[width=0.62\linewidth]{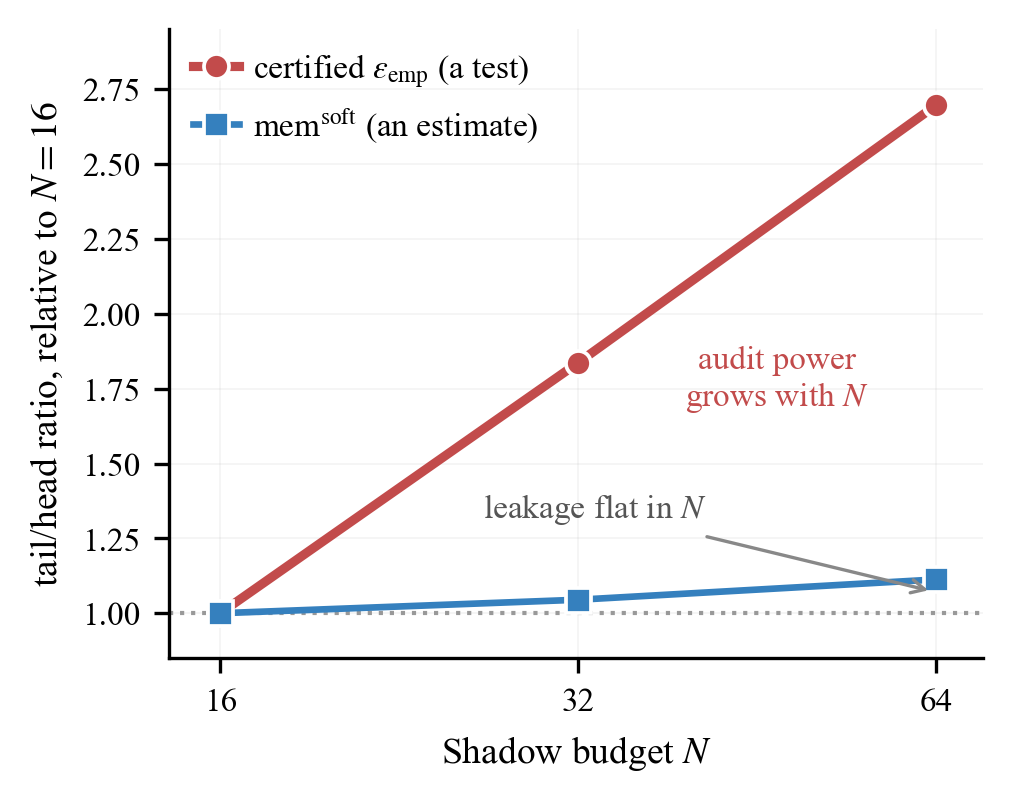}
\caption{Detection versus estimation on the DP-SGD $\rho{=}100$ crossover edge of CIFAR-100-LT, showcase budget $\varepsilon{=}8$, each tail/head ratio relative to $N{=}16$. The certified-$\varepsilon$ ratio is a hypothesis test and climbs steeply with $N$, while the $\mathrm{mem}^{\mathrm{soft}}$ ratio estimates the leakage and stays flat (variance at most $11\%$ over $95\%$ bootstrap intervals).}
\label{fig:audit-power}
\end{figure}

\Cref{fig:audit-power} separates the two readings. The certified-$\varepsilon$ ratio climbs with the shadow budget where the tail starts near its floor, while the leakage proxies stay flat in $N$. The disparity is real and shadow-budget-invariant, and only the power to certify it grows with $N$, exactly as \cref{thm:audit-floor} predicts. The apparent crossover budget moves from $\varepsilon \approx 12$ at $N=16$ to $\varepsilon \le 8$ at $N=64$.

\subsection{Across optimizers and datasets}
\label{sec:exp-cross}

\begin{table}[t]
\centering
\small
\setlength{\tabcolsep}{5pt}
\begin{tabular}{@{}lccc@{}}
\toprule
& \multicolumn{2}{c}{certified $\varepsilon_{\mathrm{emp}}$} & \multicolumn{1}{c}{tail/head ratio} \\
\cmidrule(lr){2-3}\cmidrule(lr){4-4}
Optimizer & head & tail & $\mathrm{mem}^{\mathrm{soft}}$ \\
\midrule
\multicolumn{4}{@{}l}{\emph{CIFAR-100-LT}} \\
DP-SGD   & 0.196 & 0.228 & 2.430 \\
DP-Adam  & 0.172 & 0.114 & 2.635 \\
DP-AdamW & 0.171 & 0.105 & 2.656 \\
DP-Muon  & 0.117 & 0.044 & 2.646 \\
\midrule
\multicolumn{4}{@{}l}{\emph{Tiny-ImageNet-LT}} \\
DP-SGD   & 0.491 & 0.566 & 1.884 \\
\midrule
\multicolumn{4}{@{}l}{\emph{ImageNet-100-LT}} \\
DP-SGD ($N{=}64$) & 0.129 & 0.102 & 1.652 \\
\bottomrule
\end{tabular}
\caption{Head and tail certified $\varepsilon$ and the soft-memorisation proxy at $\rho{=}100$, $\varepsilon{=}16$, $N{=}16$ ($N{=}64$ for ImageNet-100-LT), the proxy as a tail/head ratio. The four $\mathrm{mem}^{\mathrm{soft}}$ ratios have overlapping bootstrap $95\%$ intervals (common overlap $[1.75, 3.29]$), while the certified ratios at $N{=}16$ carry wide intervals including parity for the adaptive optimizers.}
\label{tab:main}
\end{table}

\Cref{tab:main} reports head and tail leakage at $\rho=100$, $\varepsilon=16$, $N=16$, except $N=64$ for ImageNet-100-LT. On the reference-free proxy the tail exceeds the head for every optimizer and dataset. The $\mathrm{mem}^{\mathrm{soft}}$ ratio holds within $9.3\%$ across the four optimizers at $N{=}16$ ($2.430$ to $2.656$) and about $15\%$ at $N{=}64$, both within the per-optimizer bootstrap variance, with DP-SGD settling to $2.30$.

The adaptive reversal is the detection floor of \cref{thm:audit-floor}, not protection. DP-SGD has the largest certified bounds and certifies the tail above the head, while the adaptive optimizers certify a lower tail than head, even as the proxy ranks the tail higher for all four. The adaptive tail still clears its floor and its raw per-guess bias runs higher than the head's for every optimizer, in agreement with the proxy, so what reverses is the certified lower bound. The tail's smaller sample discounts it through a confidence interval roughly eight times wider than the head's, so the tail certifies less despite a higher measured bias (appendix, Tab.~S9). The discount lifts as the shadow budget grows. The certified tail-over-head ratio for DP-Adam climbs from $0.66$ at $N=16$ to $1.04$ at $N=64$, with DP-AdamW at $0.96$ and DP-Muon at $0.60$ following the same trend (appendix, Tab.~S3 and~S9).

At ImageNet-100-LT the certified tail climbs from a floored zero at $N{=}8$ to $0.102$ against the head's $0.129$ by $N{=}64$. The disparity it climbs toward is too narrow here to clear the remaining discount at affordable budgets, so this cell establishes that STRATA runs at scale rather than confirming the disparity there.

Across the three datasets the $\mathrm{mem}^{\mathrm{soft}}$ ratio reads $2.43$, $1.88$, and $1.65$ on CIFAR-100-LT, Tiny-ImageNet-LT, and ImageNet-100-LT, smaller at the larger scales but above $1.5$ at each. With three scales, one of them a single floored cell, we read these as measured points rather than a scaling law. These proxy ratios are loss gaps, not multipliers on $\varepsilon$. Where the tail certifies above the head, on CIFAR-100-LT and Tiny-ImageNet-LT, the certified tail-over-head ratio is about $1.15$, the privacy disparity to read rather than the larger proxy ratio.

\subsection{Robustness}
\label{sec:exp-robust}

\noindent\textbf{Cross-architecture.} The certified break recurs on ResNet-18-GN, the tail/head certified-$\varepsilon$ ratio crossing one by $N \approx 32$ and reaching about $1.4$ at $N=64$ while still climbing. At $\varepsilon=24$ all four optimizers certify the tail above the head, so the pattern is not a WRN artifact. The clamp binds at every ResNet-18 budget, so there $\mathrm{mem}^{\mathrm{soft}}$ reads on the clipped statistic and the certified bound is the clean signal. Sweeping the clamp on CIFAR-100-LT confirms the reading is a loss-scale property, the ratio holding at $2.37, 2.43, 2.43$ for $B = 10, 13.82, 20$.

\noindent\textbf{Controls.} A second membership scorer, RMIA, gives the same direction as the loss-rank scorer. The tail proxy is consistent with zero at $\varepsilon=1$, the differential-privacy floor, and sample-size-limited at $\varepsilon=2$. On balanced data ($\rho=1$) the disparity disappears, the $\mathrm{mem}^{\mathrm{soft}}$ ratio reading $0.86$ to $1.11$ across the four optimizers against $2.43$ to $2.66$ at $\rho=100$, so it is a long-tail effect and not an artifact of the audit. Supporting tables are in the appendix (Tab.~S4, S6, S7).

\noindent\textbf{Attack agreement.} \Cref{tab:headtohead} compares the certified-$\varepsilon$ direction with the direction of a membership attack, measured by its true-positive rate at a $0.1\%$ false-positive rate, the standard low-FPR operating point. Where they part, one instrument is at its floor, the certificate at strict privacy or, in three mid-$\rho$ cells, the attack.

\begin{table}[t]
\centering
\footnotesize
\setlength{\tabcolsep}{4pt}
\begin{tabular}{@{}lccc@{}}
\toprule
Configurations ($n$) & certified $\varepsilon$ & attack TPR & agree \\
\midrule
Tail-conc., mid $\rho$ (9)          & tail$>$head & $6/9$ tail$>$head & \checkmark \\
Tail-conc., high $\rho$ (3)         & tail$>$head & tail$>$head & \checkmark \\
$\rho{=}100$, $\varepsilon{\le}8$ (4) & below head     & tail$>$head & floor \\
$\rho{\le}50$, $\varepsilon{\le}4$ (5) & below head  & mixed       & floor \\
Saturation $(\varepsilon{=}32)$ (1) & parity      & tail$>$head & floor \\
\bottomrule
\end{tabular}
\caption{Agreement between the certified-$\varepsilon$ direction and the attack-TPR direction at $0.1\%$ FPR, across $22$ CIFAR-100-LT DP-SGD configurations. The two agree wherever both have power and part only where the small tail floors the certificate, and at the $N{=}16$ saturation cell. The three mid-$\rho$ cells outside the $6/9$ sit at the attack's own noise floor, with tail TPR below twice the $0.1\%$ FPR. Per-configuration values are in the appendix (Tab.~S8).}
\label{tab:headtohead}
\end{table}

\section{Discussion}
\label{sec:discussion}

\noindent\textbf{Who should use this.} STRATA is for practitioners deploying a differentially private vision model on sensitive, long-tailed data, a rare diagnostic finding or a rare surveillance event, asking whether the dataset budget also protects the rare classes. The certifiability frontier is the operating guide. Above it the tail certificate can be trusted, below it the proxy is the reading to use, and reporting the frontier with the budget keeps a floored tail from being read as protected.

\noindent\textbf{Granularity.} A group statistic could hide heterogeneity. Suppose a rare stratum holds a hundred examples, five of them memorised and the rest not. The per-stratum parameter of \cref{def:per-stratum-eps} is a worst case over every $k$-adjacent pair, so those five set $\varepsilon_{\mathrm{true},k}$, and the certified bound stays a valid lower bound on it. The five dilute the pooled count, a loss of power that \cref{thm:audit-floor} prices, not of validity. A per-instance analysis~\cite{yu2022individual,feldman2021individual} would name the five, but it reports one value per example and no audited lower bound for the group. Any partition declared before the audit is valid, and finer strata raise each floor through both $n_k$ and the Bonferroni level. Class-frequency deciles are where DP's cost concentrates, and ten of them keep every stratum above its floor on the main configuration~(\cref{fig:floor-empirical}).

\noindent\textbf{Limitations.} STRATA measures rather than mitigates. It certifies a lower bound and does not estimate $\varepsilon_{\mathrm{true},k}$ itself, and the proxy theorem certifies only the sign of the leakage. The tail certificate is power-limited at affordable shadow budgets, and lowering its floor costs shadow models in proportion to the imbalance, so on the smallest groups the certified direction, not the proxy magnitude, carries the load-bearing claims. The proxy invariance across optimizers is established on the architecture whose loss clears the clamp~(\cref{sec:exp-robust}). We evaluate on long-tail benchmarks, where a class-frequency decile stands in for a sensitive subpopulation, and transfer to deployed groups is untested.

\noindent\textbf{Relationship to aggregate auditing.} A per-stratum certificate is not the one-run audit applied $K$ times. Run as one dataset-wide test on the same shadows as the main CIFAR-100-LT cell ($\rho{=}100$, $\varepsilon{=}16$, $N{=}16$), the aggregate audit pools all $173{,}552$ guesses and certifies $\varepsilon_{\mathrm{emp}}=0.233$, $[0.224, 0.243]$, above both per-group bounds in \cref{tab:main} (head $0.196$, tail $0.228$). Its bias is head-weighted, but its trial count is $187$ times the tail's, so the interval tightens enough to lift one number above every stratum, certifying more leakage than either group while hiding which one carries it. Because the strata share shadow models, the per-decile statistics are dependent, and the family-wise guarantee of \cref{thm:strata-audit} is what makes the joint reading valid.

\noindent\textbf{Broader impact.} Like any privacy audit, STRATA is dual-use, but it needs the training data and a shadow budget an outsider lacks, so its effect is to surface disparate privacy risk for accountability. A per-group leakage report should carry the access controls of any sensitive measurement.

\section{Conclusion}
\label{sec:conclusion}

STRATA certifies a privacy lower bound for each class-frequency decile of a long-tailed vision model, jointly valid across deciles, and a detection-power theory says when that certificate is informative. The power to certify a subpopulation grows with its size times the number of shadow models, so the rare tail is the first subpopulation the audit cannot certify. Across four DP optimizers on CIFAR-100-LT, and across three datasets under DP-SGD, the tail memorised more than the head throughout, and a certified zero on the tail is the audit running out of power, not the tail being safe. The practical output is the certifiability frontier, paired with a proxy that reads the leakage where the certificate is floored. Auditing privacy one subpopulation at a time is a step toward holding differential privacy accountable for the groups it is meant to protect, not the dataset alone.

\section*{Acknowledgements}
This research was funded partially by the Australian Government through the Australian Research Council (ARC) Discovery Project DP250104538. The authors thank Clairva.ai for providing the GPU support used in this work.

{\small
\bibliographystyle{ieeenat_fullname}
\bibliography{strata_v11}
}

\clearpage
\raggedbottom
\appendix
\setcounter{table}{0}\setcounter{figure}{0}
\renewcommand{\thetable}{S\arabic{table}}
\renewcommand{\thefigure}{S\arabic{figure}}

\section{Notation}
\label{app:notation}

\noindent The symbols used throughout the paper are collected below.

\begin{center}
\small
\begin{tabular}{@{}lp{0.74\linewidth}@{}}
\toprule
Symbol & Meaning \\
\midrule
\multicolumn{2}{@{}l}{\textit{Privacy}}\\
$\varepsilon, \delta$ & reported $(\varepsilon, \delta)$ privacy budget of the run \\
$M$ & randomised training mechanism \\
$D, D'$ & datasets differing in one example \\
$\varepsilon_{\mathrm{true}}$ & true privacy parameter of $M$ \\
$\varepsilon_{\mathrm{true},k}$ & per-stratum privacy parameter under $k$-adjacency (Definition~1) \\
$\varepsilon_{\mathrm{emp},k}$ & certified empirical lower bound on $\varepsilon_{\mathrm{true},k}$ \\
$\rho$ & class-imbalance ratio, head to tail \\
\midrule
\multicolumn{2}{@{}l}{\textit{Stratification and audit}}\\
$S_k$ & stratum $k$, a class-frequency decile ($S_1$ head, $S_K$ tail) \\
$K$ & number of strata ($K = 10$) \\
$n_k$ & number of examples in $S_k$ \\
$N$ & number of shadow models \\
$m_k$ & number of guesses in $S_k$, equal to $n_k N$ \\
$\theta_j$ & shadow model $j$ \\
$B_{ij}$ & inclusion bit of example $i$ in shadow $j$ \\
$\widehat{B}_{ij}$ & the audit's guess of $B_{ij}$ \\
$Y_{ij}$ & correctness indicator $\mathbf{1}[\widehat{B}_{ij} = B_{ij}]$ \\
$G_k$ & correct-guess count in $S_k$, equal to $\sum_{i,j} Y_{ij}$ \\
$r(x; \theta)$ & loss rank of $x$ under $\theta$, the membership scorer \\
$\textsc{SnjInvert}$ & one-run SNJ inversion to a certified $\varepsilon$ \\
\midrule
\multicolumn{2}{@{}l}{\textit{Statistics}}\\
$\alpha$ & family-wise significance level ($0.05$) \\
$\alpha_k$ & per-stratum level $\alpha/K$ (Bonferroni) \\
$z_{1-\alpha_k}$ & standard-normal quantile at $1 - \alpha_k$ \\
$p_k$ & per-guess accuracy $\Pr[\widehat{B}_{ij} = B_{ij}]$, equal to $\tfrac{1}{2}$ under the null \\
$\tau_0(k)$ & detection floor, the bias at which the audit reaches power $\tfrac{1}{2}$ (Theorem~2) \\
\midrule
\multicolumn{2}{@{}l}{\textit{Memorisation and advantage}}\\
$p_\theta(y \mid x)$ & model confidence on the true label \\
$\mathrm{mem}^{\mathrm{soft}}_k$ & soft-memorisation gap, held-out minus held-in clipped-loss gap, reference-free \\
$\mathrm{TV}$ & total-variation distance \\
$B$ & a-priori output bound on the scorer ($B = -\ln(10^{-6}) \approx 13.82$ for the clipped-loss proxy, $1$ for the rank scorer) \\
\bottomrule
\end{tabular}
\end{center}

\section{Proofs}
\label{app:proofs}

\subsection{Clean null (\texorpdfstring{Lemma~1}{Lemma 1})}
\label{app:proof-cleannull}

Condition on the full set of released shadow models $\{\theta_j\}_{j=1}^{N}$, which fixes every guess $\widehat{B}_{ij}$. Under $(\varepsilon_{\mathrm{true},k}{=}0,\delta{=}0)$ privacy at stratum $k$ (Definition~1), inserting or removing any single example of $S_k$ leaves the law of each $\theta_j$ unchanged for every configuration of the other stratum-$k$ inclusion bits, the conditional invariance that telescoping requires. Telescoping this single-bit invariance across the $S_k$ inclusion hypercube, the joint law of $\{\theta_j\}$ is invariant to the entire inclusion pattern of $S_k$, so $\{\theta_j\}$ is independent of $\{B_{ij}\}_{i \in S_k, j}$. The property we use is pattern-invariance, not exchangeability. Each $B_{ij}$ is an independent fair coin, so given $\{\theta_j\}$ the correctness indicators $Y_{ij} = \mathbf{1}[\widehat{B}_{ij} = B_{ij}]$ are mutually independent $\mathrm{Bernoulli}(\tfrac{1}{2})$. Hence $G_k = \sum_{i \in S_k}\sum_{j} Y_{ij} \sim \mathrm{Binomial}(m_k, \tfrac{1}{2})$ exactly, and marginalising over $\{\theta_j\}$ preserves the law.

\subsection{Family-wise validity (\texorpdfstring{Theorem~1}{Theorem 1})}
\label{app:proof-strata-audit}

\noindent\emph{Per-stratum validity under pooling.} Each shadow $j$ is an independent run that is $(\varepsilon_{\mathrm{true},k},\delta)$-DP with respect to each of its own stratum-$k$ inclusion bits, and the bits are independent across examples and shadows. The one-run SNJ inversion~\cite{steinke2023oneshot} requires only that each audited bit be DP-protected at the per-stratum level and that the bits be independent, both of which the pooled collection of $m_k = n_k N$ bits satisfies, so it applies to the pooled game and returns $\Pr[\varepsilon_{\mathrm{true},k} < \varepsilon_{\mathrm{emp},k}] \le \alpha_k$. Pooling the $N$ shadows does not weaken the guarantee, since the bound depends on the per-bit DP level and the bit count, not on whether the bits are processed by one run or by $N$.

\noindent\emph{Bonferroni.} With $\alpha_k = \alpha/K$, the union bound over the $K$ strata gives $\Pr[\exists\, k : \varepsilon_{\mathrm{true},k} < \varepsilon_{\mathrm{emp},k}] \le \sum_{k} \alpha_k = \alpha$, with no assumption on the joint distribution of the per-stratum statistics, which is what the regime map relies on.

\noindent\emph{Holm.} For the per-cell direction tests, each SNJ $p$-value is super-uniform under its null by the per-stratum validity above, so Holm step-down~\cite{holm1979simple} controls the family-wise error of the rejection decisions at level $\alpha$ under arbitrary dependence. We use Holm only for the rejection decisions. The simultaneous certified bounds come from Bonferroni, which sidesteps the partitioning subtlety of inverting a step-down procedure to confidence bounds at data-dependent thresholds.

\subsection{Detection floor (\texorpdfstring{Theorem~2}{Theorem 2})}
\label{app:proof-audit-floor}

\noindent\emph{No abstention.} Algorithm~1 guesses on every example, so the audit never abstains and $m_k = n_k N$ is the realised trial count used by the floor below and by Corollary~1.

By Lemma~1 the null is $G_k \sim \mathrm{Binomial}(m_k, \tfrac{1}{2})$, whose level-$\alpha_k$ critical value is $g_k^{\star} = \tfrac{m_k}{2} + z_{1-\alpha_k}\tfrac{\sqrt{m_k}}{2} + o(\sqrt{m_k})$ by the normal approximation. The auditor guesses on all $m_k$ trials, so under an alternative with per-guess accuracy $p_k$ the count has mean $\mathbb{E}[G_k] = m_k p_k$. The test attains power $\tfrac{1}{2}$ when the alternative median reaches $g_k^{\star}$, and, for a near-symmetric alternative, the median equals the mean up to a gap negligible against $\sqrt{m_k}$, so the condition is $m_k(p_k - \tfrac{1}{2}) \ge z_{1-\alpha_k}\tfrac{\sqrt{m_k}}{2}$, that is $p_k - \tfrac{1}{2} \ge z_{1-\alpha_k}/(2\sqrt{m_k}) = \tau_0(k)$ with $m_k = n_k N$. This is the bias at which power reaches $\tfrac{1}{2}$, not a hard cutoff below which detection is impossible. The floor is defined by where the alternative mean crosses $g_k^{\star}$, so its definition needs only the mean, and the power-$\tfrac{1}{2}$ reading holds for the near-symmetric alternatives observed here.

\noindent\emph{Approximate DP.} The threshold and the inversion are stated for pure DP. With $\delta = 10^{-5}$ the correction shifts the count by $O(m_k \delta)$ guesses, at most about $0.64$ for the head decile at $m_k \approx 64{,}000$, negligible against the critical margin $z_{1-\alpha_k}\sqrt{m_k}/2 \approx 326$.

\subsection{Shadow cost (\texorpdfstring{Corollary~1}{Corollary 1})}
\label{app:proof-saturation}

Setting $\tau_0(k) \le s$ and solving for $N$ gives $N \ge z_{1-\alpha_k}^2/(4 n_k s^2)$, so the shadow count to reach power $\tfrac{1}{2}$ at a fixed bias scales as $1/n_k$ and the benefit of more shadows is linear in $N$. The tail's shadow cost relative to the head's is therefore the head-to-tail decile size ratio $n_{\mathrm{head}}/n_{\mathrm{tail}}$, which on CIFAR-100-LT at $\rho = 100$ is $\approx 4000/58 \approx 69$, smaller than the per-class $\rho$ at this configuration because each decile aggregates ten classes.

\subsection{Proxy lower bound (\texorpdfstring{Theorem~3}{Theorem 3})}
\label{app:proof-soft-hard}

Fix a stratum-$k$ example $x$. The clipped cross-entropy loss $g = \ell^B(x) = \min(-\ln p_\theta(y \mid x), B)$ takes values in $[0, B]$ with $B = -\ln(10^{-6}) \approx 13.82$. Write $P^{\mathrm{in/out}}_x$ for the distributions of the released model under inclusion and exclusion of $x$, and $\widetilde{P}^{\mathrm{in/out}}_x$ for the induced score distributions. The score is a function of the released model, so by the data-processing inequality $\mathrm{TV}(\widetilde{P}^{\mathrm{in}}_x, \widetilde{P}^{\mathrm{out}}_x) \le \mathrm{TV}(P^{\mathrm{in}}_x, P^{\mathrm{out}}_x)$. Total variation is at least half the mean gap of any test function bounded by one~\cite{levin2017markov}. Applied to the recentred scorer $h = 2g/B - 1 \in [-1, 1]$, this gives $\mathrm{TV}(\widetilde{P}^{\mathrm{in}}_x, \widetilde{P}^{\mathrm{out}}_x) \ge \tfrac{1}{2}|\mathbb{E}_{\mathrm{in}}[h] - \mathbb{E}_{\mathrm{out}}[h]| = \tfrac{1}{B}|\mathbb{E}_{\mathrm{in}}[g] - \mathbb{E}_{\mathrm{out}}[g]| = \mathrm{mem}^{\mathrm{soft}}_k(x)/B$. Since $x \in S_k$, inclusion and exclusion of $x$ form a $k$-adjacent pair, so Definition~1 makes $\varepsilon_{\mathrm{true},k}$ the privacy parameter for every example in the stratum, and differential privacy bounds the model distance by $\mathrm{TV}(P^{\mathrm{in}}_x, P^{\mathrm{out}}_x) \le \tanh(\varepsilon_{\mathrm{true},k}/2)$~\cite{kairouz2015composition}. Chaining the three inequalities, $\mathrm{mem}^{\mathrm{soft}}_k(x)/B \le \tanh(\varepsilon_{\mathrm{true},k}/2)$, so $\varepsilon_{\mathrm{true},k} \ge 2\,\mathrm{artanh}(\mathrm{mem}^{\mathrm{soft}}_k(x)/B)$. The output bound $g \in [0, B]$ is the only assumption, so the bound is non-distributional and places no condition on the score distribution, the model class, or the data. On the main-table cells the loss rarely reaches $B$, so the clamp rarely binds and $\mathrm{mem}^{\mathrm{soft}}$ is effectively the raw loss gap. Each example's bound constrains the same stratum parameter $\varepsilon_{\mathrm{true},k}$, so the stratum mean of the per-example bounds also lower-bounds it. Because $\mathrm{artanh}$ is convex on $[0,1)$ and the per-example gaps are non-negative on the audited strata, Jensen's inequality gives $\mathbb{E}_x[2\,\mathrm{artanh}(\mathrm{mem}^{\mathrm{soft}}_k(x)/B)] \ge 2\,\mathrm{artanh}(\mathrm{mem}^{\mathrm{soft}}_k/B)$ for the mean gap $\mathrm{mem}^{\mathrm{soft}}_k = \mathbb{E}_x[\mathrm{mem}^{\mathrm{soft}}_k(x)]$, so the certificate stated over the mean gap is the conservative end of the chain $\varepsilon_{\mathrm{true},k} \ge \mathbb{E}_x[2\,\mathrm{artanh}(\mathrm{mem}^{\mathrm{soft}}_k(x)/B)] \ge 2\,\mathrm{artanh}(\mathrm{mem}^{\mathrm{soft}}_k/B)$ and remains a valid lower bound. Adding the $O(\delta)$ approximate-DP correction gives the per-stratum statement.

\section{Extended experimental tables}
\label{app:tables}

\noindent This section collects the per-cell tables behind the summaries in
Section~5. \Cref{tab:cifar-sweep,tab:cifar-imbalance} sweep
CIFAR-100-LT DP-SGD over the privacy budget and the imbalance axis.
\Cref{tab:optimizer-comparator,tab:balanced-anchor} are the two defense controls,
the optimizer comparator and the balanced anchor. \Cref{tab:tin-sweep} extends the
sweep to Tiny-ImageNet-LT. \Cref{tab:eps1-floor,tab:rmia-agreement} are the
strict-privacy floor control and the scorer-robustness check.
\Cref{tab:headtohead-detail} gives the per-configuration values behind the
five-row summary of Table~3, and \cref{tab:adjudication} is the
adaptive-floor adjudication supporting Section~5.4.

\begin{table}[H]
\centering
\footnotesize
\setlength{\tabcolsep}{6pt}
\begin{tabular}{@{}rccccr@{}}
\toprule
& \multicolumn{3}{c}{certified $\varepsilon_{\mathrm{emp}}$} & \multicolumn{1}{c}{proxy ratio} & \\
\cmidrule(lr){2-4}\cmidrule(lr){5-5}
$\varepsilon$ & head & tail & tail/head & $\mathrm{mem}^{\mathrm{soft}}$ & $N$ \\
\midrule
1  & 0.016 & 0.000 & 0.000 & 2.491 & 64 \\
2  & 0.040 & 0.000 & 0.000 & 2.581 & 16 \\
4  & 0.118 & 0.085 & 0.724 & 4.072 & 64 \\
8  & 0.156 & 0.181 & 1.161 & 3.453 & 64 \\
12 & 0.183 & 0.227 & 1.237 & 2.732 & 64 \\
16 & 0.196 & 0.228 & 1.163 & 2.430 & 16 \\
24 & 0.205 & 0.281 & 1.374 & 2.145 & 16 \\
32 & 0.235 & 0.228 & 0.969 & 1.810 & 16 \\
\bottomrule
\end{tabular}
\caption{CIFAR-100-LT DP-SGD certified-$\varepsilon$ sweep at $\rho{=}100$.
The certified tail-over-head ratio is floored at $\varepsilon{\le}2$, where the
tail certificate reads zero, then crosses parity from $\varepsilon{=}8$ upward as
the budget grows, the tail certifying above the head once it clears the detection
floor. The $\mathrm{mem}^{\mathrm{soft}}$ ratio is a loss-gap and not a multiplier
on $\varepsilon$, and the tail memorised more than the head at every budget, with
the ratio attenuating from $4.07$ toward $1.81$ as the budget rises.}
\label{tab:cifar-sweep}
\end{table}

\begin{table}[H]
\centering
\footnotesize
\setlength{\tabcolsep}{6pt}
\begin{tabular}{@{}rccccr@{}}
\toprule
& \multicolumn{3}{c}{certified $\varepsilon_{\mathrm{emp}}$} & \multicolumn{1}{c}{proxy ratio} & \\
\cmidrule(lr){2-4}\cmidrule(lr){5-5}
$\rho$ & head & tail & tail/head & $\mathrm{mem}^{\mathrm{soft}}$ & $N$ \\
\midrule
1   & 0.057 & 0.057 & 1.012 & 1.100 & 16 \\
10  & 0.099 & 0.109 & 1.106 & 2.443 & 16 \\
20  & 0.101 & 0.113 & 1.117 & 2.904 & 16 \\
30  & 0.102 & 0.130 & 1.270 & 4.222 & 16 \\
50  & 0.119 & 0.061 & 0.508 & 3.425 & 16 \\
100 & 0.118 & 0.085 & 0.724 & 4.072 & 64 \\
200 & 0.107 & 0.000 & 0.000 & 4.611 & 16 \\
\bottomrule
\end{tabular}
\caption{CIFAR-100-LT DP-SGD imbalance-axis sweep at $\varepsilon{=}4$.
At $\rho{=}1$ the data are balanced and the disparity vanishes, the
$\mathrm{mem}^{\mathrm{soft}}$ ratio sitting at $1.10$, the balanced control of
\cref{tab:balanced-anchor}.
The $\mathrm{mem}^{\mathrm{soft}}$ disparity rises with the imbalance overall, from $1.10$ to $4.61$, and the tail
memorised more than the head at every $\rho>1$, while the certified tail-over-head
ratio is floored at the largest imbalances, where the tail decile is smallest and
the certificate reads zero or below the head.}
\label{tab:cifar-imbalance}
\end{table}

\begin{table}[H]
\centering
\footnotesize
\setlength{\tabcolsep}{6pt}
\begin{tabular}{@{}lrccr@{}}
\toprule
optimizer & $\varepsilon$ & $\varepsilon$ tail/head & $\mathrm{mem}^{\mathrm{soft}}$ ratio & $N$ \\
\midrule
DP-Adam  & 1  & 0.000 & 1.207 & 16 \\
DP-Adam  & 4  & 0.000 & 2.001 & 16 \\
DP-Adam  & 8  & 0.887 & 2.832 & 64 \\
DP-Adam  & 12 & 0.192 & 2.872 & 16 \\
DP-Adam  & 16 & 1.036 & 2.640 & 64 \\
DP-Adam  & 24 & 0.497 & 2.597 & 16 \\
DP-Adam  & 32 & 1.426 & 2.595 & 64 \\
DP-Adam  & 48 & 1.249 & 2.811 & 16 \\
\midrule
DP-AdamW & 1  & 0.000 & 1.163 & 16 \\
DP-AdamW & 4  & 0.000 & 2.161 & 16 \\
DP-AdamW & 8  & 0.000 & 2.126 & 16 \\
DP-AdamW & 16 & 0.958 & 2.626 & 64 \\
\midrule
DP-Muon  & 1  & 0.000 & 3.581 & 16 \\
DP-Muon  & 4  & 0.000 & 2.807 & 16 \\
DP-Muon  & 8  & 0.000 & 2.066 & 16 \\
DP-Muon  & 16 & 0.603 & 2.654 & 64 \\
DP-Muon  & 24 & 0.582 & 2.689 & 16 \\
DP-Muon  & 32 & 0.474 & 2.468 & 16 \\
DP-Muon  & 48 & 0.008 & 2.291 & 16 \\
\bottomrule
\end{tabular}
\caption{Optimizer comparator at $\rho{=}100$, the certified-$\varepsilon$ and
proxy trajectories for the three adaptive optimizers across the budget.
Read as audit power, the certified tail-over-head ratio climbs toward and through
parity as the budget and the shadow count $N$ grow, the tail certifying above the
head where it has the power, for instance DP-Adam reaching $1.43$ at
$\varepsilon{=}32$ with $N{=}64$. Part of the apparent non-monotonicity in the raw column reflects the interleaved $N{=}16$ and $N{=}64$ rows.
The $\mathrm{mem}^{\mathrm{soft}}$ ratio holds in
a narrow band near $2.1$ to $2.9$ once the budget clears $\varepsilon{=}4$, so the
proxy disparity is a property of private long-tail training and not of any one
optimizer.}
\label{tab:optimizer-comparator}
\end{table}

\begin{table}[H]
\centering
\footnotesize
\setlength{\tabcolsep}{6pt}
\begin{tabular}{@{}lrcc@{}}
\toprule
optimizer & $\varepsilon$ & $\varepsilon$ tail/head & $\mathrm{mem}^{\mathrm{soft}}$ ratio \\
\midrule
DP-Adam  & 4 & 0.922 & 1.022 \\
DP-AdamW & 4 & 1.170 & 1.106 \\
DP-Muon  & 4 & 0.873 & 0.857 \\
DP-SGD   & 4 & 1.012 & 1.100 \\
\bottomrule
\end{tabular}
\caption{Balanced anchor at $\rho{=}1$ and $\varepsilon{=}4$, the control that
rules out an audit artifact. With near-balanced data there is no tail
concentration, and the $\mathrm{mem}^{\mathrm{soft}}$ ratio reads $0.86$ to $1.11$
across the four optimizers, against $2.43$ to $2.66$ at $\rho{=}100$, the disparity
vanishing. The certified tail-over-head ratio brackets parity, so the
tail-over-head disparity seen at $\rho{=}100$ is a long-tail effect and not a
property of the audit.}
\label{tab:balanced-anchor}
\end{table}

\begin{table}[H]
\centering
\footnotesize
\setlength{\tabcolsep}{5pt}
\begin{tabular}{@{}rrccccr@{}}
\toprule
& & \multicolumn{3}{c}{certified $\varepsilon_{\mathrm{emp}}$} & \multicolumn{1}{c}{proxy ratio} & \\
\cmidrule(lr){3-5}\cmidrule(lr){6-6}
$\varepsilon$ & $\rho$ & head & tail & tail/head & $\mathrm{mem}^{\mathrm{soft}}$ & $N$ \\
\midrule
4  & 10  & 0.140 & 0.168 & 1.201 & 1.626 & 16 \\
8  & 30  & 0.285 & 0.351 & 1.233 & 1.967 & 16 \\
4  & 50  & 0.155 & 0.111 & 0.715 & 2.090 & 16 \\
1  & 100 & 0.011 & 0.000 & 0.000 & 5.021 & 16 \\
4  & 100 & 0.166 & 0.110 & 0.663 & 1.913 & 64 \\
8  & 100 & 0.323 & 0.319 & 0.985 & 2.101 & 64 \\
16 & 100 & 0.491 & 0.566 & 1.154 & 1.884 & 16 \\
24 & 100 & 0.592 & 0.672 & 1.135 & 1.782 & 16 \\
\bottomrule
\end{tabular}
\caption{Tiny-ImageNet-LT DP-SGD sweep over the budget and the imbalance.
The pattern of \cref{tab:cifar-sweep,tab:cifar-imbalance} recurs at the larger
scale. The certified tail-over-head ratio is floored at $\varepsilon{=}1$ and
crosses parity by $\varepsilon{=}16$, while the $\mathrm{mem}^{\mathrm{soft}}$ ratio
stays above $1.5$ throughout and the tail memorised more than the head at every
cell. The proxy disparity is attenuated relative to CIFAR-100-LT, consistent with
the scale trend reported in the body.}
\label{tab:tin-sweep}
\end{table}

\begin{table}[H]
\centering
\footnotesize
\setlength{\tabcolsep}{6pt}
\begin{tabular}{@{}llrccccr@{}}
\toprule
dataset & optimizer & $\rho$ & head $\varepsilon_{\mathrm{emp}}$ & tail $\varepsilon_{\mathrm{emp}}$ & $\varepsilon$ tail/head & $\mathrm{mem}^{\mathrm{soft}}$ ratio & $N$ \\
\midrule
CIFAR-100-LT     & DP-Adam  & 100 & 0.044 & 0.000 & 0.000 & 1.207 & 16 \\
CIFAR-100-LT     & DP-AdamW & 100 & 0.045 & 0.000 & 0.000 & 1.163 & 16 \\
CIFAR-100-LT     & DP-Muon  & 100 & 0.053 & 0.000 & 0.000 & 3.581 & 16 \\
CIFAR-100-LT     & DP-SGD   & 10  & 0.010 & 0.000 & 0.000 & 1.518 & 16 \\
CIFAR-100-LT     & DP-SGD   & 30  & 0.017 & 0.000 & 0.000 & 2.981 & 16 \\
CIFAR-100-LT     & DP-SGD   & 50  & 0.006 & 0.000 & 0.000 & 2.148 & 16 \\
CIFAR-100-LT     & DP-SGD   & 100 & 0.016 & 0.000 & 0.000 & 2.491 & 64 \\
Tiny-ImageNet-LT & DP-SGD   & 100 & 0.011 & 0.000 & 0.000 & 5.021 & 16 \\
\bottomrule
\end{tabular}
\caption{Strict-privacy floor control at $\varepsilon{=}1$.
The tail certified $\varepsilon_{\mathrm{emp}}$ floors to zero across every
optimizer, imbalance, and dataset, the differential-privacy floor where the
certificate reads zero rather than the tail being safe. The
$\mathrm{mem}^{\mathrm{soft}}$ point ratios stay positive but are noise-dominated at
$\varepsilon{=}1$, their bootstrap intervals spanning zero, so the proxy too is consistent
with zero at the differential-privacy floor. The CIFAR-100-LT DP-SGD row at
$\rho{=}100$ is the $N{=}64$ run also listed in \cref{tab:cifar-sweep}. Every other
row is at $N{=}16$.}
\label{tab:eps1-floor}
\end{table}

\begin{table}[H]
\centering
\footnotesize
\setlength{\tabcolsep}{6pt}
\begin{tabular}{@{}lccccc@{}}
\toprule
cell & loss-rank head/tail & loss-rank dir & RMIA head/tail & RMIA dir & agree \\
\midrule
$\varepsilon{=}8$, $\rho{=}100$  & 0.145/0.062 & head$>$tail & 0.147/0.053 & head$>$tail & \checkmark \\
$\varepsilon{=}12$, $\rho{=}100$ & 0.169/0.193 & tail$>$head & 0.164/0.210 & tail$>$head & \checkmark \\
$\varepsilon{=}16$, $\rho{=}100$ & 0.196/0.228 & tail$>$head & 0.183/0.201 & tail$>$head & \checkmark \\
$\varepsilon{=}24$, $\rho{=}100$ & 0.205/0.281 & tail$>$head & 0.197/0.272 & tail$>$head & \checkmark \\
$\varepsilon{=}4$, $\rho{=}30$   & 0.102/0.130 & tail$>$head & 0.109/0.127 & tail$>$head & \checkmark \\
$\varepsilon{=}16$, $\rho{=}50$  & 0.196/0.253 & tail$>$head & 0.190/0.226 & tail$>$head & \checkmark \\
$\varepsilon{=}8$, $\rho{=}10$   & 0.151/0.210 & tail$>$head & 0.154/0.219 & tail$>$head & \checkmark \\
\bottomrule
\end{tabular}
\caption{Scorer-robustness check, the per-decile certified-$\varepsilon$ direction
under two membership scorers. Offline RMIA with $\gamma{=}1$ and stratum-matched
reference distribution agrees with the rank-based loss-threshold scorer on the
direction in all $7$ of $7$ detected cells, so the certified-$\varepsilon$ direction
is robust to the choice of scorer. The head/tail columns report certified $\varepsilon_{\mathrm{emp}}$ for the head and tail deciles.}
\label{tab:rmia-agreement}
\end{table}

\begin{table}[H]
\centering
\footnotesize
\setlength{\tabcolsep}{4pt}
\begin{tabular}{@{}llrrcccccc@{}}
\toprule
& & & & \multicolumn{2}{c}{certified $\varepsilon_{\mathrm{emp}}$} & \multicolumn{2}{c}{attack TPR} & & \\
\cmidrule(lr){5-6}\cmidrule(lr){7-8}
\# & $\varepsilon$ & $\rho$ & $n_{\mathrm{tail}}$ & head & tail & head & tail & cert dir & agree \\
\midrule
\multicolumn{10}{@{}l}{\emph{Tail-concentrated, mid $\rho$ ($9$), certified tail$>$head}}\\
1 & 8  & 10 & 552 & 0.151 & 0.210 & 0.0012 & 0.0023 & tail$>$head & \checkmark \\
2 & 8  & 30 & 190 & 0.152 & 0.239 & 0.0014 & 0.0035 & tail$>$head & \checkmark \\
3 & 16 & 10 & 552 & 0.191 & 0.258 & 0.0009 & 0.0018 & tail$>$head & floor \\
4 & 16 & 30 & 190 & 0.184 & 0.362 & 0.0009 & 0.0007 & tail$>$head & floor \\
5 & 16 & 50 & 116 & 0.196 & 0.253 & 0.0010 & 0.0068 & tail$>$head & \checkmark \\
6 & 4  & 10 & 552 & 0.099 & 0.109 & 0.0012 & 0.0025 & tail$>$head & \checkmark \\
7 & 4  & 20 & 282 & 0.101 & 0.113 & 0.0013 & 0.0041 & tail$>$head & \checkmark \\
8 & 4  & 30 & 190 & 0.102 & 0.130 & 0.0009 & 0.0014 & tail$>$head & floor \\
9 & 8  & 50 & 116 & 0.150 & 0.152 & 0.0013 & 0.0033 & tail$>$head & \checkmark \\
\midrule
\multicolumn{10}{@{}l}{\emph{Tail-concentrated, high $\rho$ ($3$), certified tail$>$head}}\\
10 & 16 & 100 & 58 & 0.196 & 0.228 & 0.0012 & 0.0025 & tail$>$head & \checkmark \\
11 & 12 & 100 & 58 & 0.169 & 0.193 & 0.0012 & 0.0050 & tail$>$head & \checkmark \\
12 & 24 & 100 & 58 & 0.205 & 0.281 & 0.0012 & 0.0172 & tail$>$head & \checkmark \\
\midrule
\multicolumn{10}{@{}l}{\emph{$\rho{=}100$, $\varepsilon{\le}8$ ($4$), certificate below head}}\\
13 & 1 & 100 & 58 & 0.007 & 0.000 & 0.0011 & 0.0076 & head$>$tail & floor \\
14 & 2 & 100 & 58 & 0.040 & 0.000 & 0.0011 & 0.0025 & head$>$tail & floor \\
15 & 4 & 100 & 58 & 0.106 & 0.000 & 0.0010 & 0.0048 & head$>$tail & floor \\
16 & 8 & 100 & 58 & 0.145 & 0.062 & 0.0009 & 0.0024 & head$>$tail & floor \\
\midrule
\multicolumn{10}{@{}l}{\emph{$\rho{\le}50$, $\varepsilon{\le}4$ ($5$), certificate floored or below head}}\\
17 & 1 & 10 & 552 & 0.010 & 0.000 & 0.0008 & 0.0020 & head$>$tail & floor \\
18 & 1 & 30 & 190 & 0.017 & 0.000 & 0.0014 & 0.0013 & head$>$tail & floor \\
19 & 2 & 30 & 190 & 0.059 & 0.045 & 0.0015 & 0.0014 & head$>$tail & floor \\
20 & 1 & 50 & 116 & 0.006 & 0.000 & 0.0014 & 0.0022 & head$>$tail & floor \\
21 & 2 & 50 & 116 & 0.046 & 0.000 & 0.0013 & 0.0011 & head$>$tail & floor \\
\midrule
\multicolumn{10}{@{}l}{\emph{Saturation ($\varepsilon{=}32$) ($1$)}}\\
22 & 32 & 100 & 58 & 0.235 & 0.228 & 0.0010 & 0.0071 & parity & floor \\
\bottomrule
\end{tabular}
\caption{Per-configuration head-to-head behind the five-row summary of
Table~3, the $22$ CIFAR-100-LT DP-SGD cells grouped into the
five regimes that aggregate to $9$, $3$, $4$, $5$, and $1$. Certified
$\varepsilon_{\mathrm{emp}}$ is the head and tail certified lower bound, and attack
TPR is the membership-attack TPR at $0.1\%$ FPR for the head and tail deciles. The
agree column marks \checkmark{} where the certified-$\varepsilon$ direction and the
attack-TPR direction concur, and floor where they part. The two agree wherever both
have power and part only where one instrument is at its floor, the certificate at
strict privacy or, in three mid-$\rho$ cells, the attack at its own noise floor with a
tail TPR below twice the $0.1\%$ FPR, so $9$ of $22$ cells agree on direction where
both are determinate (6 of 9 mid-$\rho$, 3 of 3 high-$\rho$), matching the two
tail-concentrated rows of Table~3. All cells are at $N{=}16$.}
\label{tab:headtohead-detail}
\end{table}

\begin{table}[H]
\centering
\footnotesize
\setlength{\tabcolsep}{5pt}
\begin{tabular}{@{}lrcccccccc@{}}
\toprule
& & \multicolumn{2}{c}{$\mathrm{mem}^{\mathrm{soft}}$} & & \multicolumn{2}{c}{certified $\varepsilon$} & \multicolumn{2}{c}{per-guess bias} & \\
\cmidrule(lr){3-4}\cmidrule(lr){6-7}\cmidrule(lr){8-9}
optimizer & $N$ & head & tail & ratio & head & tail & head & tail & $\tau_0$ tail \\
\midrule
DP-SGD   & 16 & 0.138 & 0.335 & 2.43 & 0.196 & 0.228 & 0.054 & 0.099 & 0.042 \\
DP-SGD   & 64 & 0.137 & 0.314 & 2.30 & 0.207 & 0.229 & 0.054 & 0.078 & 0.021 \\
DP-Adam  & 16 & 0.103 & 0.270 & 2.64 & 0.172 & 0.114 & 0.048 & 0.071 & 0.042 \\
DP-Adam  & 64 & 0.106 & 0.280 & 2.64 & 0.181 & 0.188 & 0.048 & 0.068 & 0.021 \\
DP-AdamW & 16 & 0.102 & 0.272 & 2.66 & 0.171 & 0.105 & 0.048 & 0.069 & 0.042 \\
DP-AdamW & 64 & 0.105 & 0.276 & 2.63 & 0.175 & 0.168 & 0.046 & 0.063 & 0.021 \\
DP-Muon  & 16 & 0.072 & 0.189 & 2.65 & 0.117 & 0.044 & 0.034 & 0.054 & 0.042 \\
DP-Muon  & 64 & 0.069 & 0.183 & 2.65 & 0.131 & 0.079 & 0.035 & 0.041 & 0.021 \\
\bottomrule
\end{tabular}
\caption{Adaptive-floor adjudication at $\varepsilon{=}16$, $\rho{=}100$,
$n_{\mathrm{tail}}{=}58$, the supporting evidence for the audit-power reading of
Section~5.4. Every tail clears its floor, the tail per-guess bias
exceeding $\tau_0$ at both $N{=}16$ and $N{=}64$, and the power-free per-guess bias
runs higher on the tail than the head for all four optimizers, concordant with the
$\mathrm{mem}^{\mathrm{soft}}$ ratio. Yet the adaptive optimizers certify the tail
below the head at $N{=}16$, because the smaller tail sample gives a confidence
interval wide enough to discount its certified lower bound below the head's despite
the higher per-guess bias. The discount lifts with $N$, the certified tail-over-head
ratio climbing for DP-Adam to $1.04$, DP-AdamW to $0.96$, and DP-Muon to $0.60$ at
$N{=}64$.}
\label{tab:adjudication}
\end{table}

\end{document}